\documentclass[10pt,twocolumn,letterpaper]{article}
\usepackage[pagenumbers]{cvpr}
\ifdefined\pdfobjcompresslevel
\fi
\usepackage{balance,placeins,multirow,colortbl,tabularx,microtype}
\definecolor{cvprblue}{rgb}{0.21,0.49,0.74}
\usepackage[breaklinks,colorlinks,allcolors=cvprblue]{hyperref}
\hypersetup{pdftitle={FARVLA: A Force-Aligned Real2Sim2Real Pipeline with Residual Reinforcement Learning for Force-Aware VLA Models},pdfauthor={Jiawei Gu, Yao Li, Shikun Lyu, Yuxuan Xiao, Yanyong Zhang}}
\title{FARVLA: A Force-Aligned Real2Sim2Real Pipeline\\with Residual Reinforcement Learning for Force-Aware VLA Models}
\author{Jiawei Gu\quad Yao Li$^{\dagger}$\quad Shikun Lyu\quad Yuxuan Xiao\quad Yanyong Zhang$^{\dagger}$\\[4pt]
  {\normalsize University of Science and Technology of China}\\[1pt]
  {\small $^{\dagger}$\,Corresponding authors.}}

\begin{document}
\raggedbottom
\maketitle
\begin{abstract}
Force-aware vision-language-action (VLA) models learn contact-rich manipulation from demonstrations, but collecting additional real-world interactions for reinforcement learning (RL) is costly. Training in simulation offers a way to refine these policies, yet discrepancies between simulated and real force feedback hinder transfer. We present FARVLA, a Real2Sim2Real framework that trains a gated residual policy entirely in simulation. We replay real demonstrations in simulation and train domain-specific encoders to predict future real forces and align trends across paired trajectories. A force-conditioned VLA is then adapted using demonstrations from both domains and frozen during residual training. A teacher with access to privileged simulator observations guides the residual policy, which predicts both a pose correction and a continuous weight that controls how strongly to intervene. Across four primary tasks, FARVLA achieves mean success rates of 86.0\% in simulation and 72.0\% on a real robot, exceeding the strongest baseline, TA-VLA, by 22.5 and 6.0 percentage points, respectively. When we include three additional tasks, FARVLA succeeds in 295 of 350 simulated trials (84.3\%) and 247 of 350 real-robot trials (70.6\%).
\end{abstract}

\section{Introduction}
\label{sec:intro}

\begin{figure}[t]
    \centering
    \includegraphics[width=\columnwidth]{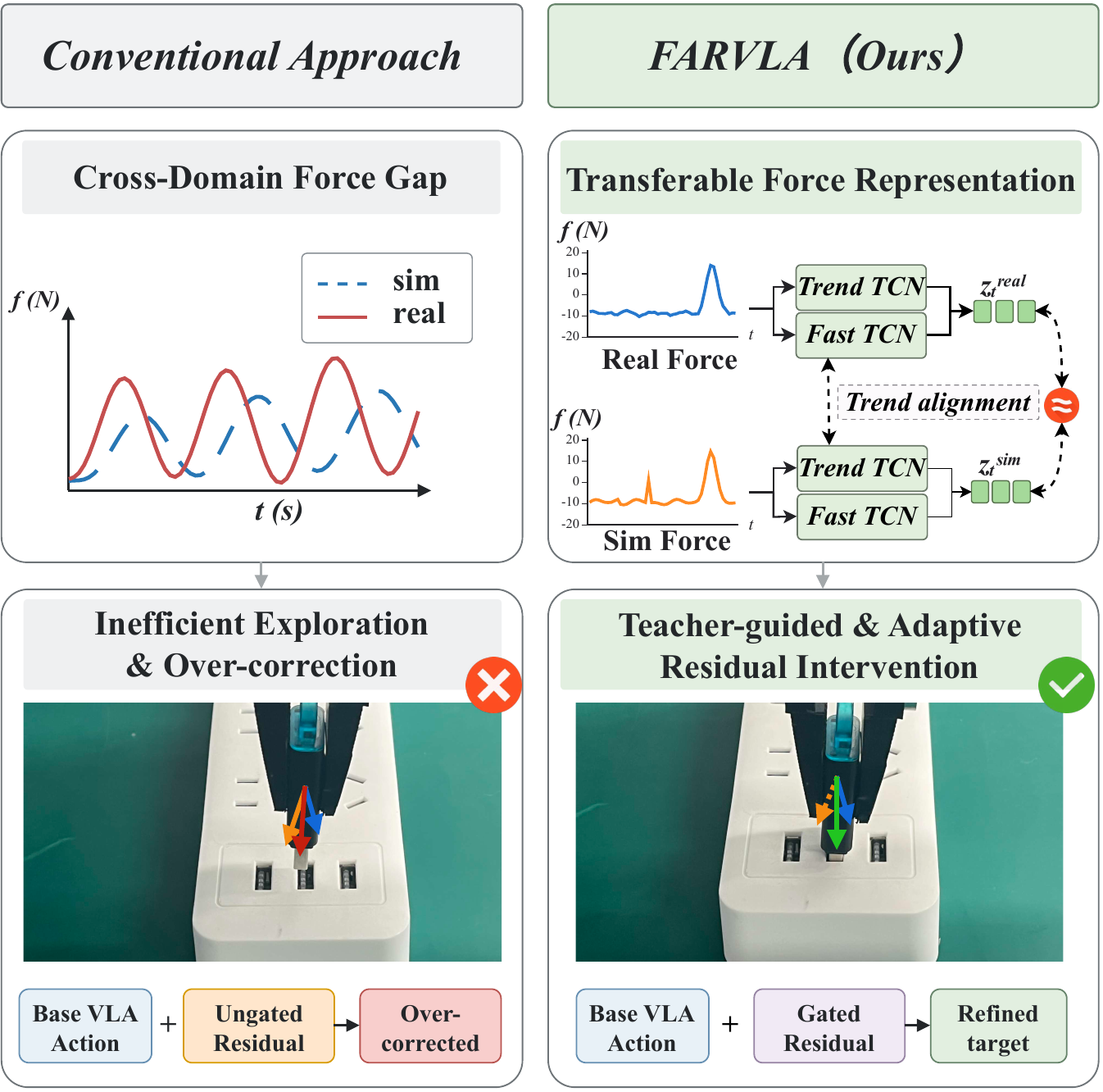}
    \caption{Motivation of FARVLA. Left: Conventional approaches face sim-to-real discrepancies in force feedback, inefficient exploration, and excessive action corrections caused by uncontrolled residuals. Right: FARVLA learns transferable cross-domain force representations and refines pretrained VLA actions in post-training through teacher-guided, gated residual reinforcement learning.}
    \label{fig:farvla_intro}
\end{figure}

Recent force-aware Vision-Language-Action (VLA) models~\cite{rw_foar,rw_forcevla,rw_tavla, rw_forceldm} have demonstrated promising performance in high-precision and contact-rich manipulation by incorporating force feedback into action prediction~\cite{rw_rt2,rw_openvla,rw_pi0}.
They can refine the actions according to real-time force feedback.
Despite these advances, force-aware VLA models predominantly rely on imitation learning from limited demonstrations, which constrains their ability to further optimize manipulation policies through interaction feedback.
Reinforcement learning (RL) for VLA post-training offers a promising way to further refine these policies through interaction-driven optimization. However, real-world RL~\cite{rw_rehearsevla2026,rw_wagenmaker2024} is costly and risky, particularly for contact-rich manipulation, where unsafe exploration can cause excessive contact forces and hardware damage. Simulation-based RL~\cite{rw_rehearsevla2026,rw_wagenmaker2024,rw_transic} provides an alternative scheme, enabling further policy optimization without the risks and costs of physical exploration.

Despite its potential, transferring simulation-based reinforcement learning to force-aware VLA models faces two key challenges. First, the discrepancy between simulated and real force feedback limits the transferability of contact knowledge. Even under similar contact conditions, simulated and real forces may exhibit different magnitudes and temporal responses, making it difficult to transfer contact interaction knowledge learned in simulation to real-world manipulation.
Second, conventional residual RL methods~\cite{rw_johannink,rw_focuscontact2026} face inefficient exploration in high-dimensional action spaces and lack explicit control over residual interventions. The high-dimensional action space makes residual policy exploration inefficient, leading to unnecessary action search in initial RL learning. Additionally, the residual manner may introduce unnecessary or excessive corrections into the actions, potentially disrupting behaviors of pretrained VLA models. These challenges raise a critical question: How can we bridge the sim-to-real force discrepancy to effectively transfer simulated contact knowledge for force-aware VLA models?

To address these challenges, we propose FARVLA, a Real2Sim2Real residual reinforcement learning framework that leverages simulated contact interactions to enhance force-aware VLA policies for real-world contact-rich manipulation.
To this end, first, to effectively use force data in the simulator, we introduce a cross-domain force dynamics alignment mechanism to learn domain-consistent representations from simulated and real force feedback. Given corresponding manipulation trajectories in simulation and the real world, we align the latent representations of force variations and temporal dynamics rather than enforcing strict numerical consistency between force measurements. This enables the model to capture transferable contact information despite differences in force magnitudes and sensor characteristics.
Second, to improve residual policy optimization, we further develop a teacher-guided gated residual RL approach. With privileged observations, a teacher policy provides informative action correction priors that guide student exploration through policy distillation, reducing the need for inefficient trial-and-error interactions. Meanwhile, an adaptive gating mechanism dynamically controls the contribution of residual actions to the pretrained VLA policy, enabling targeted corrections while limiting unnecessary interventions. In this way, our framework combines efficient exploration with controlled policy refinement for force-aware VLA models.

We evaluate FARVLA on four primary contact-rich manipulation tasks: single-peg insertion, dual-peg insertion, USB insertion, and plate sliding. We also evaluate three additional tasks with different contact geometries (Appendix~\ref{sec:additional_contact_tasks}). FARVLA achieves average success rates of 86.0\% in simulation and 72.0\% on real robots, exceeding the strongest baseline averages of 63.5\% and 66.0\% by 22.5 and 6.0 percentage points, respectively. Ablation studies examine the individual and combined effects of force encoding and residual RL, as well as the role of learned adaptive gating.

Our main contributions are summarized as follows:
\begin{itemize}
    \item We propose FARVLA, a Real2Sim2Real residual reinforcement learning framework that leverages simulated contact interactions to enhance force-aware VLA policies for real-world contact-rich manipulation, reducing reliance on costly real-world exploration.

    \item We introduce a cross-domain force dynamics alignment mechanism that enables the transfer of simulated contact knowledge by aligning force variations and temporal dynamics rather than strict numerical consistency.

    \item We develop a teacher-guided gated residual RL approach that improves action exploration efficiency through teacher-distilled action correction priors and adaptively controls residual refinements to preserve pretrained policy stability during contact-rich manipulation tasks.
\end{itemize}

\section{Related Work}
\label{sec:related}

\begin{figure*}[t]
    \centering
    \includegraphics[page=1,width=\textwidth]{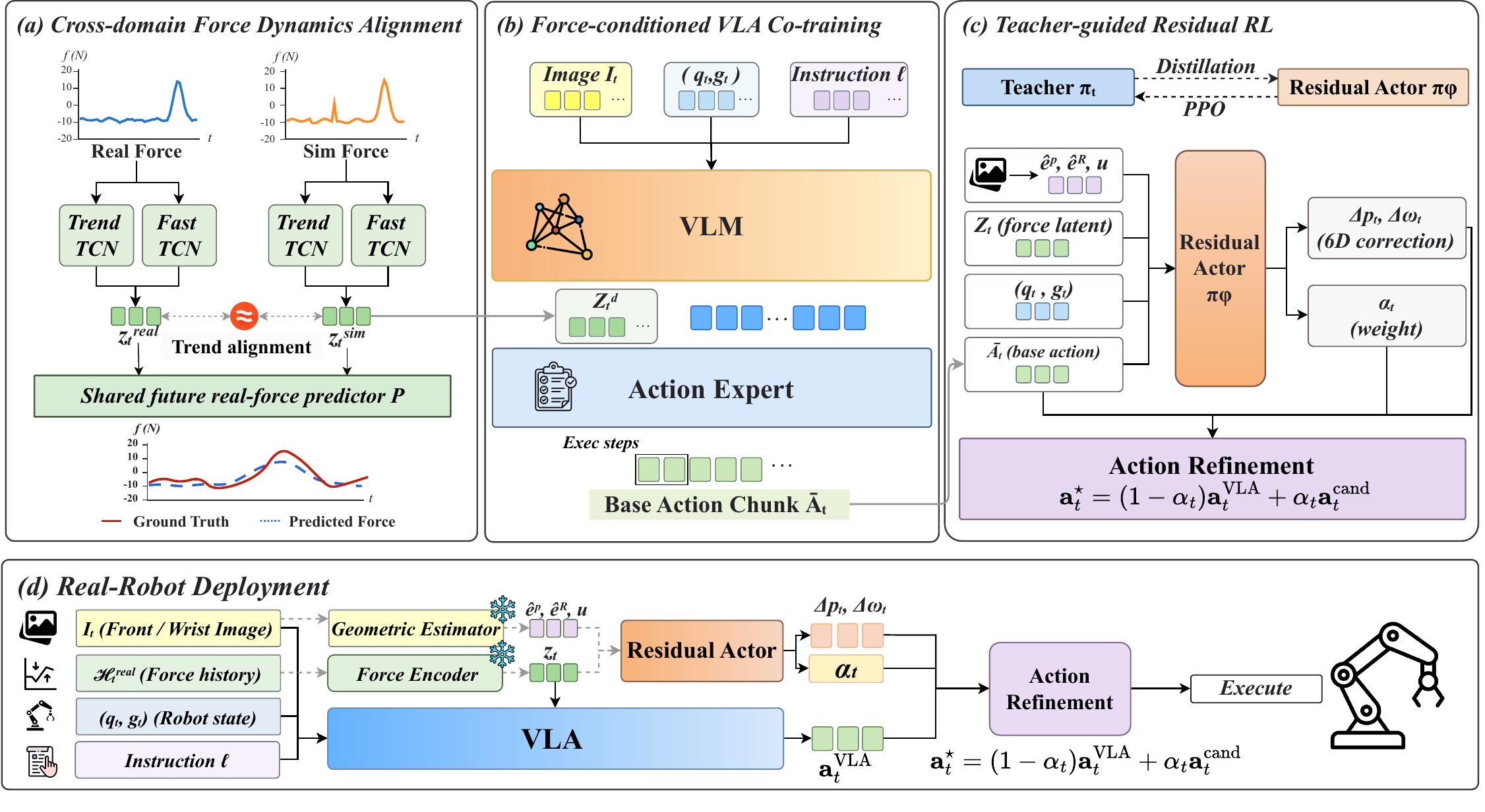}
    \caption{
    Overview of FARVLA.
    (a) Cross-domain Force Dynamics Alignment: Real and simulated force signals are encoded into force latent features, with trend alignment and a shared future real-force predictor to learn transferable force representations. (b) Force-conditioned VLA Co-training: The aligned force representations are integrated into the VLA model, which is jointly trained on real-world and simulated data. (c) Teacher-guided Residual RL: A teacher policy guides residual actor learning through distillation and PPO, while a learnable refinement weight adaptively controls the magnitude of action refinement. (d) Real-robot Deployment: The VLA generates base actions, which are refined by a residual actor conditioned on real-time force feedback, visual information, and robot states before execution.
    }
    \label{fig:farvla_overview}
\end{figure*}

\paragraph{Vision--language--action models and force-aware manipulation.}
Vision--language--action (VLA) models, such as RT-2~\cite{rw_rt2}, OpenVLA~\cite{rw_openvla}, and $\pi_0$~\cite{rw_pi0}, leverage large-scale pretraining to enable general-purpose robotic manipulation. However, contact-rich tasks require physical feedback beyond visual observations. Recent force-aware approaches, including FoAR~\cite{rw_foar}, ForceVLA~\cite{rw_forcevla}, and TA-VLA~\cite{rw_tavla}, incorporate force or torque information into action prediction. ForceVLA2~\cite{rw_forcevla2} further explores hybrid force--position control, while FAVLA~\cite{rw_favla} introduces adaptive inference rates and dynamic force fusion for contact-sensitive action refinement. Despite these advances, transferring force-conditioned VLA policies between real and simulated environments remains challenging because force measurements and contact dynamics can differ across domains. These differences complicate the direct reuse of policies trained with simulated force feedback on physical robots.

\paragraph{Cross-domain physical representation learning.}
Predictive representation learning has been explored to capture physical interaction dynamics beyond direct action imitation~\cite{rw_lee,rw_psr}. Meanwhile, simulation-based approaches such as IndustReal~\cite{rw_industreal}, FORGE~\cite{rw_forge}, and TRANSIC~\cite{rw_transic} demonstrate the potential of simulation and physical feedback for contact-rich manipulation. However, real and simulated force measurements can differ substantially even under similar contact conditions, making direct force correspondence unreliable. FARVLA addresses this challenge through domain-specific, dual-timescale force encoders supervised by a shared future real-force prediction objective. This gives both domains a common predictive target while allowing their encoders to retain domain-specific force characteristics, without requiring pointwise waveform alignment.

\paragraph{Residual reinforcement learning for policy adaptation.}
Residual reinforcement learning improves existing controllers by learning corrective actions while preserving their nominal behavior~\cite{rw_johannink,rw_silver}. Recent approaches extend this principle to pretrained manipulation policies. ResiP~\cite{rw_resip} learns residual corrections around frozen action-chunked policies, while ResFiT~\cite{rw_resfit} and PLD~\cite{rw_pld} explore residual adaptation and recovery-based policy improvement. More closely related, VLaRL~\cite{rw_vlarl} trains simulation-based residual policies using aligned vision--language features. In contrast, FARVLA learns cross-domain force representations for nominal VLA conditioning and uses a separate geometry- and force-aware residual policy to predict six-dimensional pose corrections together with a continuous weight that scales each correction during action refinement.

\section{Method}
\label{sec:method}
We propose FARVLA, a simulation-based reinforcement learning framework that enhances force-conditioned Vision-Language-Action (VLA) policies for contact-rich manipulation. FARVLA combines cross-domain force representation learning with teacher-guided residual reinforcement learning to bridge the sim-to-real force gap and enable adaptive action refinement. Sec.~\ref{sec:overview} provides an overview of the framework, including real-to-sim reconstruction and demonstration replay. Sec.~\ref{sec:force_repr} introduces cross-domain force dynamics alignment for learning transferable force representations. Sec.~\ref{sec:alignment_vla} describes force-conditioned VLA co-training using real and simulated demonstrations. Sec.~\ref{sec:residual_rl} presents teacher-guided residual reinforcement learning for adaptive action refinement. Sec.~\ref{sec:implementation} provides implementation details.

\subsection{Framework Overview}
\label{sec:overview}
As shown in Fig.~\ref{fig:farvla_overview}, FARVLA consists of three main components: cross-domain force dynamics alignment, force-conditioned VLA co-training, and teacher-guided residual reinforcement learning.

We first reconstruct the real-world workspace in simulation and replay real demonstrations to obtain simulated trajectories with approximately matched contact conditions. To bridge the sim-to-real force gap, we learn domain-specific force encoders that map real and simulated force histories into a shared representation space through future-force prediction and temporal trend alignment. The learned force representations are then integrated into a pretrained VLA, which is co-trained on real and simulated demonstrations to obtain a force-conditioned nominal policy.

Building on the frozen co-training policy, we perform teacher-guided residual reinforcement learning in simulation. The residual policy leverages geometric estimates, force representations, and robot states to predict pose corrections and adaptive gating weights, with privileged teacher guidance facilitating policy learning. During real-world deployment, the nominal VLA and residual policy operate jointly using real-robot observations, without additional real-world reinforcement learning.

\subsection{Cross-Domain Force Dynamics Alignment}
\label{sec:force_repr}

Given a causal force history $\mathcal H_t^d$ at timestep $t$, the domain-specific encoder $E_d$ extracts a force latent $z_t^d$, where $d\in\{\mathrm{real},\mathrm{sim}\}$. The force-conditioned VLA predicts a nominal action chunk from visual observations $I_t$, robot state $(q_t,g_t)$, instruction $\ell$, and recent force latents:
\begin{equation}
\begin{aligned}
z_t^d &= E_d(\mathcal H_t^d),\\
\bar A_t &= \pi_\theta(I_t,q_t,g_t,Z_t^d,\ell),
\end{aligned}
\label{eq:nominal_policy}
\end{equation}
where $Z_t^d$ denotes the sequence of recent force latents.

\paragraph{Dual-timescale force encoding.}
To capture sustained contact loads and rapid force variations, we causally decompose each normalized force history into a slowly varying trend and a transient component. Both streams are augmented with temporal differences and sampling intervals, then encoded by separate causal temporal convolutional networks (TCNs):
\begin{equation}
z_t^d =
\left[
E_d^{\mathrm{trend}}(x_{t-H+1:t}^{d,\mathrm{trend}}),
E_d^{\mathrm{fast}}(x_{t-H+1:t}^{d,\mathrm{fast}})
\right].
\label{eq:dual_branch_encoder}
\end{equation}
The concatenated features form a 32-dimensional force latent. Real and simulation encoders share this architecture with separate parameters.

\begin{figure*}[t]
    \centering
    \includegraphics[width=\textwidth]{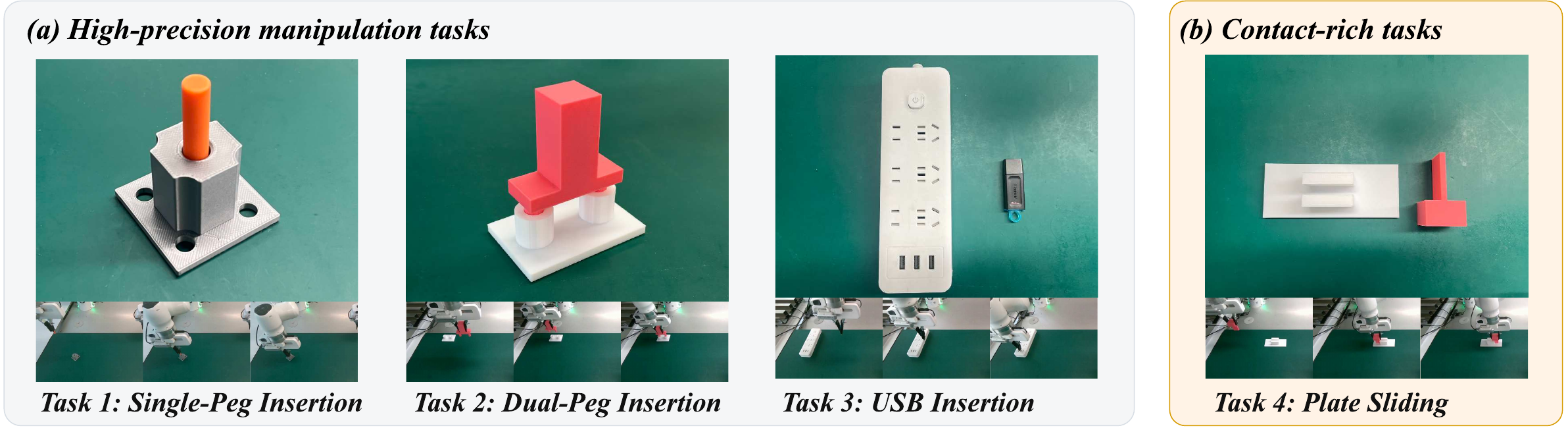}
    \caption{Task configurations and real-robot execution. (a) High-precision manipulation tasks: single-peg insertion, dual-peg insertion, and USB insertion. (b) Plate sliding as a contact-rich task. For each task, the upper image shows the objects and fixture, and the lower strip shows three real-robot execution stages.}
    \label{fig:task_examples}
\end{figure*}

\begin{table*}[t]
    \centering
    \caption{\textbf{Task-wise success rates (\%).} Each method was evaluated in 50 trials per task and domain. Averages weight the four tasks equally. Underlining marks the strongest baseline in each column. $\Delta$ gives FARVLA's gain over that baseline in percentage points.}
    \label{tab:main_results}
    \small
    \setlength{\tabcolsep}{3pt}
    \renewcommand{\arraystretch}{1.07}
    \begin{tabularx}{\textwidth}{l*{2}{cc>{\centering\arraybackslash}X>{\centering\arraybackslash}Xc}}
        \toprule
        \multirow{2}{*}{Method}
            & \multicolumn{5}{c}{Simulation}
            & \multicolumn{5}{c}{Real robot} \\
        \cmidrule(lr){2-6}\cmidrule(lr){7-11}
            & Single-peg & Dual-peg & USB & Plate & Average
            & Single-peg & Dual-peg & USB & Plate & Average \\
        \midrule
        \multicolumn{11}{@{}l}{\textit{Baselines}} \\
        $\pi_0$ & 28 & 30 & 38 & 20 & 29.0 & 44 & 26 & 24 & 28 & 30.5 \\
        $\pi_{0.5}$ & 22 & 28 & 62 & 24 & 34.0 & 36 & 18 & 28 & 44 & 31.5 \\
        ForceVLA & 56 & \underline{50} & 72 & 34 & 53.0 & 50 & 50 & 70 & \underline{72} & 60.5 \\
        TA-VLA & \underline{70} & 48 & \underline{78} & \underline{58} & \underline{63.5} & \underline{64} & \underline{56} & \underline{74} & 70 & \underline{66.0} \\
        \midrule
        \multicolumn{11}{@{}l}{\textit{Proposed method}} \\
        \rowcolor{cvprblue!12}
        \textbf{FARVLA (full)} & \textbf{88} & \textbf{100} & \textbf{92} & \textbf{64} & \textbf{86.0}
            & \textbf{72} & \textbf{58} & \textbf{82} & \textbf{76} & \textbf{72.0} \\
        \midrule
        \rowcolor{cvprblue!6}
        \textit{$\Delta$ vs. best baseline (pp)} & +18 & +50 & +14 & +6 & +22.5 & +8 & +2 & +8 & +4 & +6.0 \\
        \bottomrule
    \end{tabularx}
\end{table*}

\paragraph{Cross-Domain Force Alignment.}
A shared prediction head $P$ maps the force latent from either domain to a sequence of $K$ future real-world force samples:
\begin{equation}
\hat F_{u+1:u+K}^{\mathrm{real}}
=
P(z_t^d),
\label{eq:shared_prediction}
\end{equation}
Since each simulation trajectory is generated by one-to-one replay of a real demonstration, simulated and real force histories are paired by timestep $(u=t)$, with future real-force samples serving as prediction targets for both domains.

We combine future-force prediction, domain-specific reconstruction, trend alignment, and auxiliary regularization:
\begin{equation}
\mathcal L_{\mathrm{enc}}
=
\mathcal L_{\mathrm{pred}}
+
\lambda_{\mathrm{rec}}\mathcal L_{\mathrm{rec}}
+
\lambda_{\mathrm{align}}\mathcal L_{\mathrm{align}}
+
\mathcal L_{\mathrm{aux}}.
\label{eq:encoder_loss}
\end{equation}
Here, $\mathcal L_{\mathrm{pred}}$ supervises future real-force prediction, and $\mathcal L_{\mathrm{rec}}$ reconstructs each domain's observed force history, including the current sample, through a domain-specific decoder. The alignment term $\mathcal L_{\mathrm{align}}$ encourages consistency between slowly varying trend features, while transient responses remain domain-specific. Auxiliary regularization $\mathcal L_{\mathrm{aux}}$ further preserves force variations, spectral characteristics, and peak responses while regularizing the learned representations. Appendix~\ref{sec:suppl_implementation} gives the loss definitions and weights.

We first train the real-force encoder and shared prediction head on real demonstrations. Both are then frozen while the simulation-force encoder learns from simulated histories and their timestep-aligned real-force targets.

\subsection{Force-Conditioned VLA Co-training}
\label{sec:alignment_vla}

We integrate the learned force representations into a pretrained $\pi_0$ backbone~\cite{rw_pi0}. The domain-specific force encoders remain frozen, and their latent features are projected into conditioning tokens for the VLA action expert, enabling force-conditioned action prediction while preserving the original visual, language, and robot-state conditioning.

For each task, we adapt the VLA policy using real and simulated demonstrations with equally weighted flow-matching losses:
\begin{equation}
\mathcal L_{\mathrm{VLA}}
=
\frac{1}{2}
\mathbb E_{\mathcal D_{\mathrm{real}}}
[\mathcal L_{\mathrm{FM}}]
+
\frac{1}{2}
\mathbb E_{\mathcal D_{\mathrm{sim}}}
[\mathcal L_{\mathrm{FM}}],
\label{eq:mixed_policy_loss}
\end{equation}
where $\mathcal L_{\mathrm{FM}}$ denotes the conditional flow-matching loss of the pretrained $\pi_0$ backbone.

Each demonstration uses its corresponding domain-specific force encoder. The resulting force-conditioned VLA serves as the nominal policy and remains frozen during subsequent residual reinforcement learning.

\subsection{Teacher-Guided Residual RL}
\label{sec:residual_rl}

\paragraph{Geometry- and force-aware state representation.}
To compensate for local geometric errors and undesirable contact interactions, we introduce a residual actor conditioned on robot states, force latents, geometric estimates, and the base VLA action. These geometric estimates, including relative position and orientation errors and their uncertainty, are predicted by a visual estimator from front-view and wrist-view RGB images.

To further leverage privileged information available in simulation, we adopt an asymmetric actor--critic architecture, where the critic accesses simulator states to facilitate policy learning, while the actor relies only on observations available during real-world deployment.

\paragraph{Adaptive gated residual action refinement.}
Given the geometric estimates, force latents, robot states, and base VLA actions, the residual actor jointly predicts a six-dimensional pose correction and a continuous gating weight:
\begin{equation}
\begin{aligned}
(\Delta p_t,\Delta\omega_t,\beta_t)
    &=\pi_\phi(\hat e_t^p,\hat e_t^R,u_t,
    Z_t,q_t,g_t,\bar A_t),\\
\alpha_t&=\sigma(\beta_t),
\end{aligned}
\label{eq:learned_intervention}
\end{equation}
where $\Delta p_t$ and $\Delta\omega_t$ denote translational and rotational corrections, respectively, while $\alpha_t\in(0,1)$ controls the contribution of the residual correction.

We construct a candidate position from the previous command and interpolate it with the VLA target:
\begin{equation}
\begin{aligned}
p_t^{\mathrm{cand}}
    &=p_{t-1}^{\mathrm{acc}}+\Delta p_t,\\
p_t^\star
    &=(1-\alpha_t)\bar p_t
      +\alpha_t p_t^{\mathrm{cand}}.
\end{aligned}
\label{eq:residual_target}
\end{equation}
Here, $\bar p_t$ is the original VLA target and $p_{t-1}^{\mathrm{acc}}$ is the previously accepted command. Orientation is refined analogously on $\mathrm{SO}(3)$, followed by workspace and inverse-kinematics checks before the final action is executed.

\paragraph{Teacher-guided residual policy optimization.}
To improve exploration efficiency, we initialize the residual actor through imitation learning from a task-specific teacher with access to privileged simulator observations. The teacher provides six-dimensional local pose corrections and binary intervention labels, supervising the residual actions and gating weights through action regression and binary cross-entropy losses, respectively.

We then optimize the residual policy using proximal policy optimization (PPO)~\cite{rw_ppo}, with rewards encouraging task progress and completion while penalizing excessive contact forces and unstable action corrections.

During early PPO training, teacher guidance is retained through a decaying imitation loss:
\begin{equation}
\mathcal L_{\mathrm{RL}}
=
\mathcal L_{\mathrm{PPO}}
+
\lambda_T(k)\mathcal L_{\mathrm{imit}},
\end{equation}
where $\lambda_T(k)$ decreases with training iteration $k$, gradually shifting optimization from teacher supervision toward interaction rewards.

The teacher and privileged critic are used only during training. During deployment, the residual actor adjusts execution targets using force latents and robot-available observations, while leaving the frozen VLA outputs unchanged.

\subsection{Implementation Details}
\label{sec:implementation}

We adapt the pretrained $\pi_0$ backbone using LoRA, while keeping the domain-specific force encoders frozen throughout VLA co-training. The resulting force-conditioned VLA predicts 50-step action chunks and replans after every ten executed actions. The residual actor operates at 10 Hz and outputs six-dimensional pose corrections together with a continuous gating weight. Residual reinforcement learning is performed entirely in simulation using PPO, initialized with teacher demonstrations and subsequently optimized with a gradually decaying imitation loss. Appendix~\ref{sec:suppl_implementation} describes the networks, hyperparameters, and rewards.

\section{Experiments}
\label{sec:experiments}

\subsection{Experimental Setup}
\label{sec:experimental_setup}

\paragraph{Tasks and robotic platform.}
We evaluate FARVLA on four contact-rich manipulation tasks: single-peg insertion, dual-peg insertion, USB insertion, and plate sliding. Experiments are conducted using a Franka Research 3 robot equipped with front-view and wrist-view RGB cameras and estimated external force/torque feedback. Corresponding simulation environments are developed in Isaac Sim. The three insertion tasks test alignment followed by constrained object motion, while plate sliding tests sustained lateral contact. These tasks require precise motion adjustments under varying contact constraints. Figure~\ref{fig:task_examples} shows representative real-world execution stages for the four tasks.

\paragraph{Demonstrations and training.}
Our dataset contains 150 real-world teleoperation demonstrations and 150 corresponding simulation trajectories obtained through one-to-one replay of the real demonstrations. Both datasets contain 40/40/40/30 trajectories for single-peg insertion, dual-peg insertion, USB insertion, and plate sliding, respectively. Of the 150 simulation replays, 145 passed validation and were retained for adaptation (Table~\ref{tab:suppl_demonstrations}). We co-train the force-conditioned VLA using demonstrations from both domains and freeze its parameters during subsequent simulation-based residual reinforcement learning. Evaluation trials are conducted separately and are excluded from both VLA co-training and residual reinforcement learning.

\paragraph{Evaluation protocol.}
To ensure fair comparisons, all methods are evaluated under consistent initial conditions and success criteria for each task, with the object already grasped at the beginning of each trial. Table~\ref{tab:main_results} reports results from 50 trials per task and method in each domain. In both simulation and real-world environments, fixed-weight ablation experiments (Table~\ref{tab:learned_alpha_ablation}) use 50 trials per task, while USB contact evaluations (Table~\ref{tab:sim_contact_summary}) use 25 trials per method. Four-task averages are computed as unweighted means. Contact-analysis success rates are computed from separate evaluation trials.

\subsection{Simulation and Real-World Evaluation}
\label{sec:main_evaluation}

We compare FARVLA with the vision--language--action baselines $\pi_0$ and $\pi_{0.5}$ and the force-aware baselines ForceVLA and TA-VLA. Table~\ref{tab:main_results} reports per-task success rates and average performance across four contact-rich manipulation tasks in both simulation and real-world environments.

\paragraph{Simulation evaluation.}
FARVLA achieves an average success rate of 86.0\%, outperforming TA-VLA, the strongest baseline, by 22.5 percentage points. The largest task-wise improvement occurs in dual-peg insertion, where FARVLA succeeds in all 50 trials, exceeding the best baseline by 50 percentage points. Improvements are also observed across the remaining three tasks.

\paragraph{Real-robot evaluation.}
FARVLA achieves a 72.0\% average success rate, surpassing TA-VLA by 6.0 percentage points. Across tasks, it improves over the strongest task-specific baseline by 8 percentage points on single-peg and USB insertion, 2 points on dual-peg insertion, and 4 points on plate sliding. These consistent improvements across all four tasks demonstrate the effectiveness of simulation-trained residual refinement for real-world manipulation under diverse contact constraints.

\begin{table}[t]
    \centering
    \caption{\textbf{Force encoding and residual RL across different VLA architectures.} Both architectures are initialized from pretrained $\pi_0$. Unweighted four-task mean success rates (\%). The highlighted row combines both components using the TA-VLA architecture.}
    \label{tab:component_ablations}
    \small
    \setlength{\tabcolsep}{5pt}
    \renewcommand{\arraystretch}{1.08}
    \begin{tabularx}{\columnwidth}{Xcc}
        \toprule
        Configuration & \multicolumn{2}{c}{Mean success rate (\%)} \\
        \cmidrule(lr){2-3}
         & Sim. $\uparrow$ & Real $\uparrow$ \\
        \midrule
        \multicolumn{3}{@{}l}{\textit{TA-VLA architecture}} \\
        Baseline & 63.5 & 66.0 \\
        + Force encoder (FH-VLA) & 65.0 & 67.5 \\
        + Residual RL & 75.0 & 69.5 \\
        \rowcolor{cvprblue!12}
        \textbf{+ Encoder + RL (FARVLA)} & \textbf{86.0} & \textbf{72.0} \\
        \midrule
        \multicolumn{3}{@{}l}{\textit{ForceVLA architecture}} \\
        Baseline & 53.0 & 60.5 \\
        + Force encoder & 60.0 & 58.5 \\
        + Residual RL & 79.0 & 61.5 \\
        + Force encoder + residual RL & 81.5 & 67.5 \\
        \bottomrule
    \end{tabularx}
\end{table}

\begin{table}[t]
    \centering
    \caption{Effect of gating weight. Four-task mean success rates (\%). Fixed-weight controls use 50 trials per task in each domain, with $\alpha=0.5$ or $1$ applied at inference without retraining the motion policy. Setting $\alpha=0$ recovers FH-VLA; learned-weight FARVLA uses the main-evaluation results.}
    \label{tab:learned_alpha_ablation}
    \small
    \setlength{\tabcolsep}{5pt}
    \renewcommand{\arraystretch}{1.08}
    \begin{tabularx}{\columnwidth}{Xcc}
        \toprule
        Configuration & \multicolumn{2}{c}{Mean success rate (\%)} \\
        \cmidrule(lr){2-3}
         & Sim. $\uparrow$ & Real $\uparrow$ \\
        \midrule
        \multicolumn{3}{@{}l}{\textit{Fixed gating weight}} \\
        FH-VLA ($\alpha=0$; no RL) & 65.0 & 67.5 \\
        Fixed $\alpha=0.5$ + residual RL & 70.0 & 63.5 \\
        Fixed $\alpha=1$ + residual RL & 18.0 & 31.0 \\
        \midrule
        \multicolumn{3}{@{}l}{\textit{Learned gating weight}} \\
        \rowcolor{cvprblue!12}
        \textbf{FARVLA (learned $\alpha_t$)} & \textbf{86.0} & \textbf{72.0} \\
        \bottomrule
    \end{tabularx}
\end{table}

\begin{figure*}[t]
    \centering
    \includegraphics[width=\textwidth]{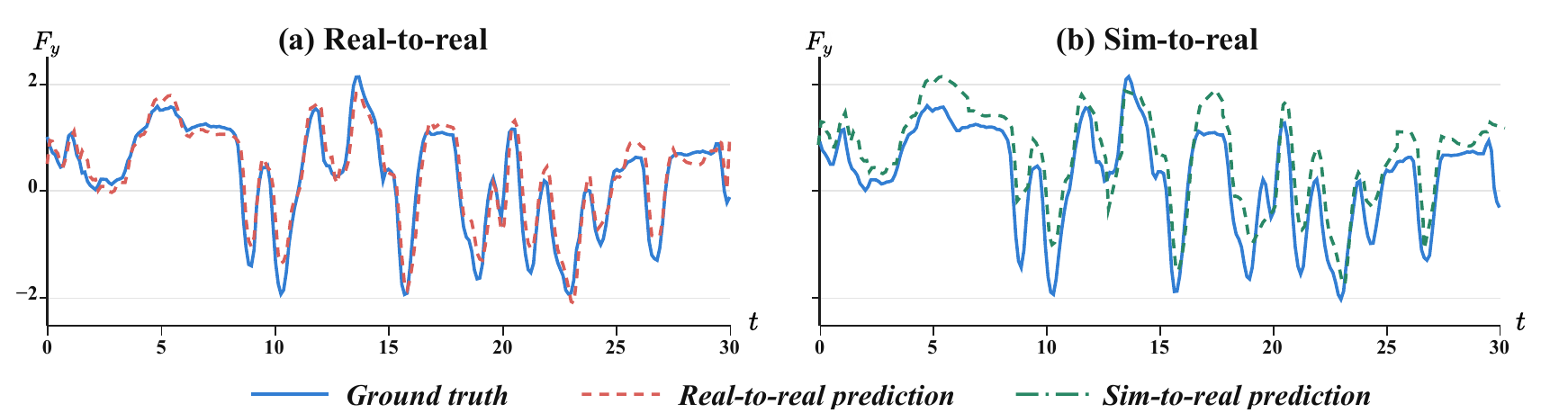}
    \caption{Future real-force predictions for the same force sequence ($F_y$ in N). (a) Real-to-real prediction. (b) Sim-to-real prediction. Both predictions share the same ground-truth target; Table~\ref{tab:force_prediction_metrics} reports validation-set metrics.}
    \label{fig:force_prediction_examples}
\end{figure*}

\begin{table}[t]
    \centering
    \caption{Force reconstruction and future real-force prediction on the validation set. Future-force targets comprise the next five three-axis real-world force samples. Both real and simulated inputs are evaluated against corresponding future real-force targets. Lower RMSE and higher Pearson correlation indicate better predictions.}
    \label{tab:force_prediction_metrics}
    \small
    \setlength{\tabcolsep}{2pt}
    \begin{tabular*}{\columnwidth}{@{\extracolsep{\fill}}p{0.54\columnwidth}cc}
        \toprule
        Evaluation & \multicolumn{2}{c}{Metric} \\
        \cmidrule(lr){2-3}
         & RMSE $\downarrow$ (N) & Pearson $r$ $\uparrow$ \\
        \midrule
        \multicolumn{3}{@{}l}{\textit{Current-force reconstruction}} \\
        Real-domain force & 0.657 & 0.950 \\
        Sim-domain force & 0.330 & 0.875 \\
        \midrule
        \multicolumn{3}{@{}l}{\textit{Future real-force prediction}} \\
        Real input $\rightarrow$ real target & 0.848 & 0.843 \\
        Sim input $\rightarrow$ real target & 1.187 & 0.773 \\
        \bottomrule
    \end{tabular*}
\end{table}

\begin{figure*}[t]
    \centering
    \includegraphics[width=\textwidth]{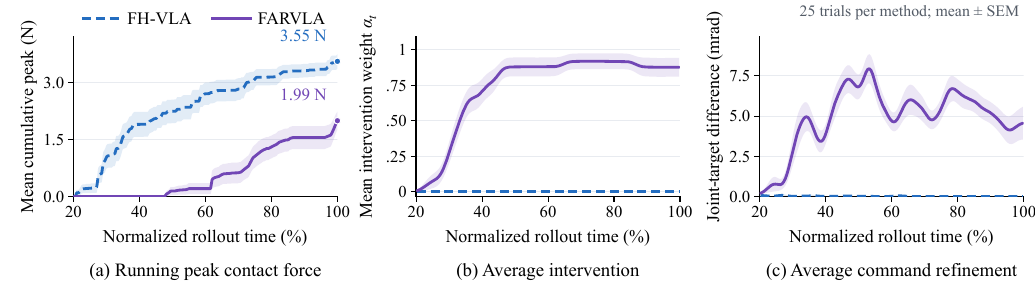}
    \caption{USB-insertion contact behavior over 25 simulation trials per method, including failures. (a) Mean running peak contact force (N). The running peak is computed as the maximum contact force observed up to each normalized time point. (b) Mean gating weight $\alpha_t$. (c) Mean joint-target difference between executed and nominal VLA commands (mrad). Time is normalized to rollout duration (20--100\% shown). Panels (b) and (c) are smoothed for visualization; shading indicates $\pm1$ SEM.}
    \label{fig:sim_intervention_trace}
\end{figure*}

\paragraph{Additional tasks.}
On L-slot sliding, shaped-peg insertion, and sleeve-on-post assembly, FARVLA averages 82.0\% success in simulation and 68.7\% on the robot. Appendix~\ref{sec:additional_contact_tasks} reports the per-task results and the combined evaluation across all seven tasks.

\subsection{Ablation Studies}
\label{sec:ablations}

For each of TA-VLA and ForceVLA, we compare the baseline, encoder-only, RL-only, and combined configurations. These comparisons examine the individual and combined effects of force encoding and residual RL across different VLA architectures.

\paragraph{Force encoding and residual RL.}
Table~\ref{tab:component_ablations} shows that force encoding and residual RL provide complementary benefits across both VLA architectures in simulation and reality. Under TA-VLA, combining both components improves simulation and real-world success by 11.0 and 2.5 percentage points over residual RL alone, respectively. Under ForceVLA, the combined configuration achieves 67.5\% real-world success, outperforming both encoder-only (58.5\%) and RL-only (61.5\%) configurations. These results demonstrate the complementary benefits of learned force representations and residual refinement for sim-to-real transfer.

\paragraph{Learned gating weight.}
Table~\ref{tab:learned_alpha_ablation} compares learned and fixed gating weights. Fixed weights of $\alpha=0.5$ and $\alpha=1$ achieve simulation success rates of 70.0\% and 18.0\%, respectively. Learned gating achieves 86.0\% simulation and 72.0\% real-world success, outperforming the best fixed setting in each domain by 16.0 and 4.5 percentage points, respectively. These results demonstrate the effectiveness of adaptive residual intervention in improving policy performance.

\subsection{Force Reconstruction and Prediction}
\label{sec:force_prediction_analysis}
We evaluate force reconstruction and future real-force prediction using validation-set RMSE and Pearson correlation (Table~\ref{tab:force_prediction_metrics}). The reconstruction metrics assess within-domain preservation of force signals, whereas the prediction metrics evaluate whether both encoders capture dynamics predictive of a shared real-force target. Using the same prediction target across domains allows us to assess whether simulated force histories encode information relevant to real-world contact dynamics.

For future-force prediction, real-to-real and sim-to-real inputs achieve RMSEs of 0.848 N and 1.187 N, with correlations of 0.843 and 0.773, respectively. The sim-to-real correlation indicates that simulated force histories retain meaningful information about real-world contact dynamics. These results support shared predictive supervision for learning cross-domain force representations without requiring numerical agreement between raw simulated and real measurements. Figure~\ref{fig:force_prediction_examples} illustrates both predictions against the same real-force reference.

\subsection{Contact Behavior Analysis}
\label{sec:contact_analysis}
\begin{table}[t]
    \centering
    \scriptsize
    \setlength{\tabcolsep}{4pt}
    \renewcommand{\arraystretch}{1.12}
    \caption{USB-insertion contact evaluation (25 trials per method and domain). Success is reported as S/N (\%); peak force is mean $\pm$ standard deviation. Simulation uses object--fixture force; the robot uses estimated external force.}
    \label{tab:sim_contact_summary}
    \begin{tabularx}{\columnwidth}{>{\raggedright\arraybackslash}X c c}
        \toprule
        Method & Success (S/N; \%) & Peak force (N) \\
        \midrule
        \multicolumn{3}{l}{\textbf{Simulation}} \\
        ForceVLA & 6/25 (24\%) & $4.12\pm1.48$ \\
        ForceVLA + Enc. + RL & 14/25 (56\%) & $3.25\pm1.01$ \\
        FH-VLA & 7/25 (28\%) & $3.55\pm0.95$ \\
        \rowcolor{cvprblue!12}
        \textbf{FARVLA} & \textbf{17/25 (68\%)} & $\mathbf{1.99\pm1.19}$ \\
        \midrule
        \multicolumn{3}{l}{\textbf{Real Robot}} \\
        ForceVLA & 15/25 (60\%) & $12.67\pm2.53$ \\
        ForceVLA + Enc. + RL & 19/25 (76\%) & $11.24\pm1.53$ \\
        FH-VLA & 17/25 (68\%) & $12.47\pm2.35$ \\
        \rowcolor{cvprblue!12}
        \textbf{FARVLA} & \textbf{21/25 (84\%)} & $\mathbf{10.58\pm1.95}$ \\
        \bottomrule
    \end{tabularx}
\end{table}

We evaluate USB-insertion contact behavior using 25 trials per method in each domain (Table~\ref{tab:sim_contact_summary}). Peak-force reductions are evaluated relative to the corresponding baseline within each domain, using object--fixture contact forces in simulation and estimated external forces on the real robot. We jointly analyze task success and peak contact forces to assess both manipulation performance and contact intensity. Figure~\ref{fig:sim_intervention_trace} further illustrates the evolution of contact forces and residual action refinement across matched simulation trials. The temporal analysis additionally examines learned gating weights and joint-target corrections to characterize adaptive residual intervention throughout execution.

\paragraph{Success and peak-force comparison.}
Compared with FH-VLA, FARVLA improves USB-insertion success by 40 and 16 percentage points in simulation and on the real robot, with mean peak-force reductions of 43.9\% and 15.2\%, respectively. Under ForceVLA, combining force encoding and residual RL yields success gains of 32 and 16 percentage points, alongside peak-force reductions of 21.1\% and 11.3\%. These results demonstrate consistent contact-performance improvements across different VLA architectures.

\paragraph{Adaptive residual refinement during execution.}
Figure~\ref{fig:sim_intervention_trace} shows that FARVLA maintains lower running peak contact forces than FH-VLA throughout the plotted execution. The learned intervention weight $\alpha_t$ increases initially and then stabilizes, dynamically regulating the contribution of residual corrections. Meanwhile, the joint-target difference between executed and nominal VLA commands continues to vary, reflecting the combined effects of gating weights and predicted corrections. These results illustrate how adaptive residual intervention refines nominal VLA actions while reducing contact forces during execution.

\FloatBarrier

\section{Conclusion}
\label{sec:conclusion}

We presented FARVLA, a Real2Sim2Real framework that enhances force-aware VLA policies through simulation-based residual RL without costly real-world RL training. Cross-domain force dynamics alignment and VLA co-training enable transferable force representations, while teacher-guided gated residual RL adaptively refines pretrained VLA actions. The nominal VLA remains frozen during residual training, preserving its pretrained policy. On the four primary tasks, success rates reach 86.0\% in simulation and 72.0\% on the robot, exceeding TA-VLA by 22.5 and 6.0 percentage points, respectively. Across all seven tasks, the corresponding rates are 84.3\% and 70.6\%. In a separate USB-insertion evaluation, FARVLA also improves success and reduces mean peak force relative to FH-VLA.

\clearpage

{\small
  \balance\bibliographystyle{ieeenat_fullname}
  \bibliography{main}
}
\clearpage
\nobalance
\appendix
\flushbottom
\twocolumn[{
    \centering
    {\Large\bfseries Supplementary Material\par}
    \vspace{0.8em}
}]
\section{Experimental Setup}
\label{sec:suppl_setup}

\subsection{Real-Robot Platform}
\label{sec:suppl_robot_platform}

\paragraph{Hardware and observations.}
All seven tasks use a Franka Research 3 (FR3) with a parallel gripper (Fig.~\ref{fig:suppl_fr3_platform}). A fixed Intel RealSense camera views the workspace, and a wrist-mounted RealSense camera views the gripper. Both streams provide $640\times480$ RGB at a nominal 10~Hz. The fixed view captures workspace context, while the wrist camera provides a closer view of the gripper and nearby objects.

\paragraph{Force feedback.}
The state field \textsf{O\_F\_ext\_hat\_K} reports the estimated wrench at the stiffness frame in base coordinates. The force encoder uses only its translational components $(F_x,F_y,F_z)$ in newtons and excludes torque.

\paragraph{Policy execution.}
The VLA predicts a 50-action chunk of absolute seven-joint targets and gripper commands; the controller executes ten actions at 10~Hz before replanning. The residual actor refines each executed target using the force latent and estimated geometry (Sec.~\ref{sec:suppl_geometry_details}).

\subsection{Demonstrations and VLA Adaptation}
\label{sec:suppl_demonstrations}
Table~\ref{tab:suppl_demonstrations} lists the 150 real demonstrations for the four primary tasks and their 150 simulation replays. Validation retains 145 replays for adaptation. Each evaluation starts with the object grasped, under consistent initial conditions across methods. We evaluate each method over 50 trials per task and domain. Each of the three additional tasks contributes 40 real demonstrations and corresponding replays, giving 270 real demonstrations across seven tasks.

\smallskip\noindent
\begin{minipage}{\columnwidth}
    \centering
    \captionsetup{type=table}
    \caption{Demonstrations and completion conditions for the four primary tasks. Counts are real, replayed, and retained trajectories.}
    \label{tab:suppl_demonstrations}
    \small
    \setlength{\tabcolsep}{3pt}
    \begin{tabularx}{\columnwidth}{@{}lc>{\raggedright\arraybackslash}X@{}}
        \toprule
        Task & Counts & Completion condition \\
        \midrule
        Single-peg & 40/40/40 & Peg inserted into the hole \\
        Dual-peg & 40/40/36 & Both pegs inserted into the holes \\
        USB & 40/40/39 & Plug inserted into the target port \\
        Plate sliding & 30/30/30 & Plate passes through the guide \\
        \bottomrule
    \end{tabularx}
\end{minipage}
\par\smallskip\vspace{4pt}

We adapt the pretrained $\pi_0$ backbone with LoRA using balanced real and simulated batches (batch size 8, 30,000 steps). Inputs include the task instruction, RGB observations, robot state, and ten recent 32-dimensional force latents from the corresponding frozen encoder. Training targets are joint offsets. During inference, the current joint configuration is added to these offsets to obtain absolute targets for execution in simulation and on the robot.

\newpage
\begingroup
\setlength{\textfloatsep}{16pt plus 2pt minus 3pt}
\begin{figure}[t]
    \centering
    \includegraphics[width=0.95\columnwidth]{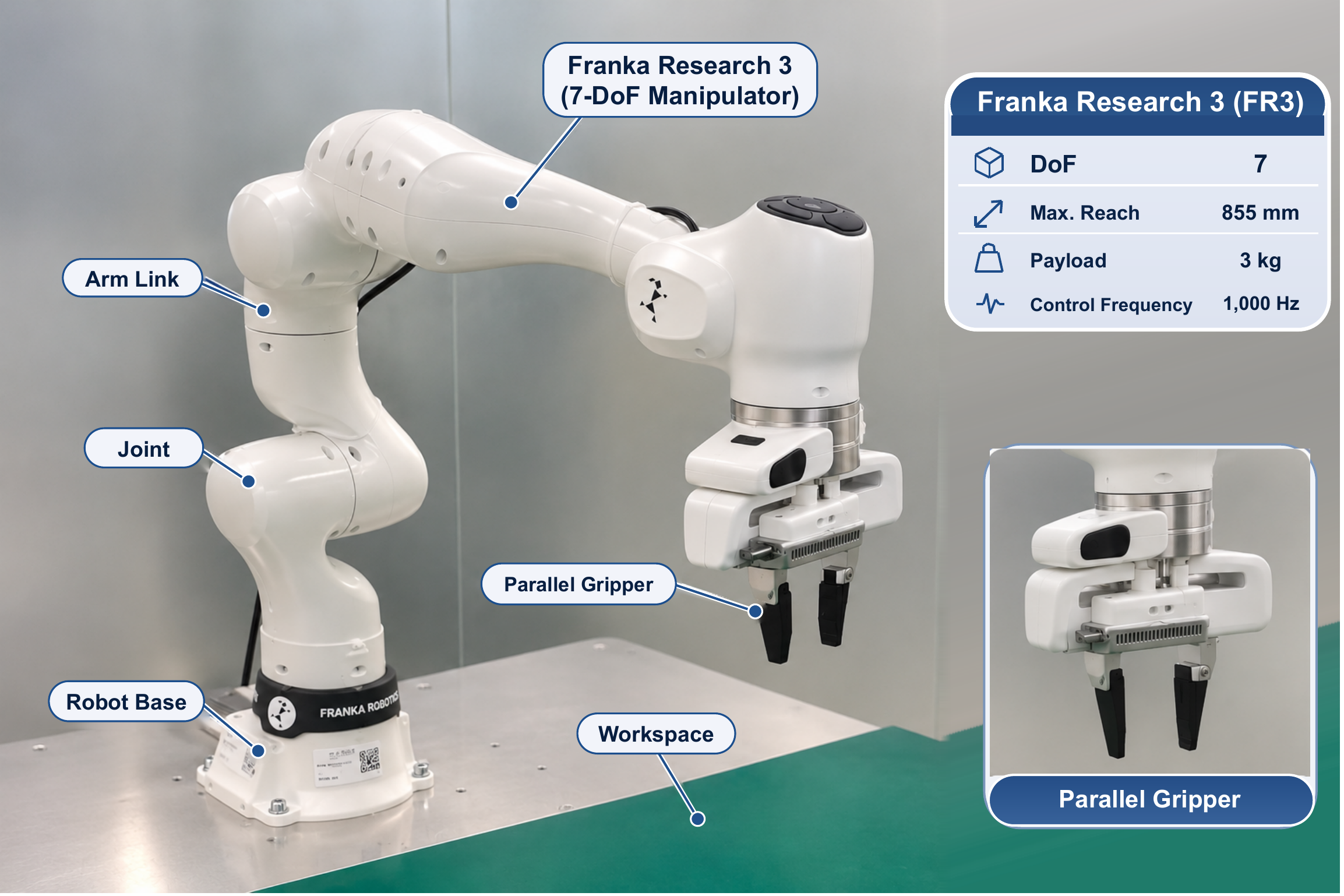}
    \caption{Franka Research 3 and its parallel gripper. The inset shows robot specifications and the 1~kHz control interface rate.}
    \label{fig:suppl_fr3_platform}
    \par\smallskip
    \includegraphics[width=\columnwidth]{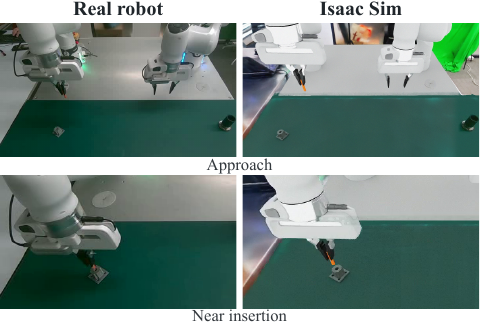}
    \caption{Single-peg reconstruction during approach and near insertion, shown from the front camera.}
    \label{fig:suppl_real_to_sim}
\end{figure}

\subsection{Simulation Environment Reconstruction}
\label{sec:suppl_reconstruction}

We recreate the tabletop workspace in Isaac Sim with a Franka articulation, its gripper, and separate peg and fixture assets. We place the fixture relative to the robot base and calibrate the simulated front and wrist cameras to reproduce the physical views. Figure~\ref{fig:suppl_real_to_sim} shows the workspace during approach and the peg and socket near insertion. Each replay initializes the robot and fixture from the corresponding demonstration and follows the recorded arm motion. Single-peg replay uses the terminal tool pose to locate the hole in the table plane. We sample lighting, exposure, focal length, and table color once per rollout. The rendered RGB views and robot states feed VLA co-training. The simulation encoder takes the three translational components of the link wrench expressed in the robot's base frame.

\clearpage
\endgroup
\subsection{Primary-Task Evaluation}
\label{sec:suppl_primary_evaluation}
\paragraph{Evaluation protocol.}
Each trial starts with the task object already grasped. Methods are evaluated under consistent task-specific initial conditions, with 50 trials per task and method in each domain. A trial succeeds when the corresponding task is completed. All compared methods follow the same task-specific success criteria within each domain. We report the unweighted mean of the four per-task success rates. Simulated rollouts have a 60~s time budget, and a safety interruption or timeout before task completion is recorded as failure. Robot trials use the same task goals and are scored separately from simulation. The evaluation focuses on contact-rich manipulation after grasp acquisition rather than the preceding grasping process.

\paragraph{Single-peg insertion.}
The robot aligns the held peg with the target hole and inserts it. The 50 simulation cases use recorded arm configurations from 40 demonstrations, with ten configurations repeated. For each case, the hole position is sampled independently within $\pm50$~mm along both table-plane axes relative to its recorded position. The peg reaches the target when its planar distance from the hole center is below 3~mm and its signed vertical offset from the hole reference is below 3~mm at a control step.

\paragraph{Dual-peg insertion.}
The robot aligns the two held pegs with their corresponding holes and seats both simultaneously. The simulated pegs have a 12~mm diameter and are spaced 50~mm apart, with 13~mm-diameter holes. The simulation checks both peg-to-hole fits and insertion depths, a planar target error below 1.2~mm, a height error below 2~mm, and an insertion-axis tilt below $3^\circ$. The seated part must remain held and stable over a 0.5~s window. These criteria jointly assess the alignment and seating of both pegs under coupled geometric constraints.

\paragraph{USB insertion.}
The robot aligns the grasped plug with the designated USB-A port and inserts it while retaining the grasp. Simulated success requires a connector depth of at least 11.3~mm, a valid shell and tongue fit, and a plug-axis tilt below $3^\circ$. The fit check evaluates the connector shell and the socket tongue throughout the final hold. The seated configuration and grasp must remain stable for 0.5~s.

\paragraph{Plate sliding.}
The robot guides the held plate through the fixture opening. The simulated pass requires at least 5~mm of descent and 5~mm of approach to the entrance, unless the initial pose is already within 5~mm of it. The plate must then traverse continuously to the opposite exit while remaining grasped. During the crossing, its center stays inside the opening, its height error is at most 4~mm, and its tilt stays within the nominal tolerance plus 0.02~rad.

\newpage
\section{Implementation Details}
\label{sec:suppl_implementation}

\subsection{Force Encoder Formulation}
\label{sec:suppl_encoder_details}

\paragraph{Preprocessing and architecture.}
For each domain $d\in\{\mathrm{real},\mathrm{sim}\}$, the force encoder uses up to $H=32$ causal samples of base-frame force at approximately 10~Hz. The encoder uses measured sample intervals $\Delta t_k$ and normalizes force channel $c$ as $x_{k,c}^{d}=(F_{k,c}^{d}-\mu_c^d)/\sigma_c^d$, where $\mu_c^d$ is the training mean and $\sigma_c^d=\max(\operatorname{std}_{\mathrm{train}}(F_c^d),10^{-3})$. A time-aware exponential moving average, initialized with the first sample in each window, decomposes $x_k$ into trend $\ell_k$ and transient $h_k$ as follows.
\begin{equation}
\begin{aligned}
\eta_k&=1-\exp(-\Delta t_k/\tau),\qquad \tau=0.3\,\mathrm{s},\\
\ell_k&=\ell_{k-1}+\eta_k(x_k-\ell_{k-1}),\\
h_k&=x_k-\ell_k.
\end{aligned}
\label{eq:suppl_ema}
\end{equation}
The two seven-dimensional branch inputs are $u_k^{\mathrm{trend}}=[\ell_k,\Delta\ell_k,\Delta t_k/0.1]$ and $u_k^{\mathrm{fast}}=[h_k,\Delta x_k,\Delta t_k/0.1]$. Each branch uses a $7\!\to\!64$ linear stem with GELU and five causal residual temporal convolution blocks with 64 channels, kernel size 3, and dilations $(1,2,4,8,16)$. Each branch projects the last time step onto 16 features. Their concatenation gives the force latent $z_t^d\in\mathbb{R}^{32}$.

\paragraph{Prediction and reconstruction.}
The shared predictor maps $32\!\to\!64\!\to\!15$ with GELU to produce five normalized three-axis real-force samples. Writing $y$ for the future real-force target, $\hat y=P(z_t^d)$ for the prediction, and $\operatorname{MSE}_m$ for masked mean squared error, the prediction objective is
\begin{equation}
\begin{aligned}
\mathcal{L}_{\mathrm{pred}}={}&\operatorname{MSE}_{m_f}(\hat y,y)\\
&+0.25\operatorname{MSE}_{\Delta m_f}(\Delta\hat y,\Delta y)\\
&+0.1\mathcal{P}(\hat y,y;m_f).
\end{aligned}
\label{eq:suppl_pred_loss}
\end{equation}
$\mathcal{P}$ penalizes squared differences in maximum absolute magnitudes and includes a half-weighted peak position term. For a window of length $T$, the soft peak position on channel $c$ is $p_c(a)=\sum_j \frac{j}{T-1}\operatorname{softmax}_j(|a_{j,c}|/0.25)$. The position term applies to channels whose normalized targets span more than $0.1$ over the window.

Each domain has two $16\!\to\!64\!\to\!48$ reconstruction heads. They estimate trend $\hat\ell$ and transient $\hat h$ for the most recent 16 samples in the input domain. Their sum gives the normalized waveform $\hat x=\hat\ell+\hat h$. With $\Delta$ denoting consecutive temporal differences, the reconstruction terms are
\begin{equation}
\begin{aligned}
\mathcal{L}_{\mathrm{wave}}={}&\tfrac12\operatorname{MSE}_{m_h}(\hat x,x)\\
&+\tfrac12\operatorname{MSE}_{m_h}(\hat\ell,\ell)\\
&+\tfrac12\operatorname{MSE}_{m_h}(\hat h,h),\\
\mathcal{L}_{\mathrm{hist}\text{-}\Delta}={}&\operatorname{MSE}_{\Delta m_h}(\Delta\hat x,\Delta x),\\
\mathcal{L}_{\mathrm{peak,hist}}={}&\mathcal{P}(\hat x,x;m_h).
\end{aligned}
\label{eq:suppl_reconstruction_loss}
\end{equation}

\subsection{Cross-Domain Encoder Training}

\paragraph{Spectral and latent regularization.}
The spectral loss measures squared complex Fourier error of Hann-windowed reconstruction residuals. The complete 8-sample windows start at offsets 0, 4, and 8, and the 16-sample window starts at 0. Frequencies at or above $0.25$ cycles per sample receive double weight. For the $D=32$ latent coordinates, we use the regularized standard deviation $s_j$ and the sample covariance $C_{jk}$ computed over valid latents.
\begin{equation*}
\begin{aligned}
s_j&=\sqrt{\tfrac1N\textstyle\sum_i(z_{ij}-\bar z_j)^2+10^{-4}},\\
C_{jk}&=\tfrac1{N-1}\textstyle\sum_i(z_{ij}-\bar z_j)(z_{ik}-\bar z_k).
\end{aligned}
\end{equation*}
Here $N$ is the number of valid latents. The variance--covariance regularizer is
\begin{equation}
\mathcal{L}_{\mathrm{VC}}=\frac{1}{D}\sum_{j=1}^{D}[\max(0,0.5-s_j)]^2+\frac{1}{D}\sum_{j\ne k}C_{jk}^{2}.
\label{eq:suppl_vc}
\end{equation}

\paragraph{Trend alignment.}
We average trend features over $n\in\{4,8,16\}$ steps as $\bar z^d_{t,n}=\frac{1}{n}\sum_{j=0}^{n-1}z^{d,\mathrm{trend}}_{t-j}$. The loss matches the means and first differences over valid windows.
\begin{equation}
\begin{aligned}
\mathcal{L}_{\mathrm{align}}&=\frac16\sum_{n\in\{4,8,16\}}A_n,\\
A_n&=\operatorname{MSE}_{m_n}(\bar z_n^s,\operatorname{sg}(\bar z_n^r))\\
&\quad+0.5\operatorname{MSE}_{\Delta m_n}(
\Delta\bar z_n^s,\operatorname{sg}(\Delta\bar z_n^r)).
\end{aligned}
\label{eq:suppl_trend_align}
\end{equation}
Here $s$ and $r$ denote the simulated and real domains, and $\operatorname{sg}$ stops gradients. The complete encoder objective reads
\begin{equation}
\begin{aligned}
\mathcal{L}_{\mathrm{enc}}={}&\mathcal{L}_{\mathrm{pred}}+0.5\mathcal{L}_{\mathrm{wave}}
    +0.25\mathcal{L}_{\mathrm{hist}\text{-}\Delta}\\
&+0.1\mathcal{L}_{\mathrm{spec}}+0.1\mathcal{L}_{\mathrm{peak,hist}}
    +0.01\mathcal{L}_{\mathrm{VC}}\\
&+\lambda_{\mathrm{align}}\mathcal{L}_{\mathrm{align}}.
\end{aligned}
\label{eq:suppl_encoder_full}
\end{equation}
The alignment weight $\lambda_{\mathrm{align}}$ is 0 for the real encoder and 0.1 for simulation adaptation. In the main paper, $\mathcal L_{\mathrm{rec}}=\mathcal L_{\mathrm{wave}}+0.5\mathcal L_{\mathrm{hist}\text{-}\Delta}$ with $\lambda_{\mathrm{rec}}=0.5$, giving weight 0.25 to each waveform, trend, and transient MSE.

\paragraph{Training schedule.}
We train the real encoder, reconstruction heads, and shared predictor on real trajectories. The real encoder and heads initialize their simulation counterparts. During adaptation, the real encoder and predictor stay frozen, and gradients flow through the predictor to the simulation encoder. Both stages use AdamW (learning rate $3\times10^{-4}$, weight decay $10^{-4}$), batches of 32, gradient-norm clipping at 3, up to 200 epochs, and patience of 20. The simulation split inherits the real trajectory assignments, with 116 replays for training and 29 for validation. We balance sampling by task and trajectory, and give greater weight to windows where the force changes quickly.

\paragraph{Replay timestep correspondence.}
Section~\ref{sec:force_repr} expresses timestep pairing on the aligned replay timeline. Single-peg replays share the recorded timestamps and pair directly by frame index. For retimed trajectories, the saved source-frame index $u$ places each simulation sample on the original demonstration timeline. At fractional indices, we linearly interpolate the real trend latent at $u$ and the five future real-force targets at $u+1,\ldots,u+5$ within each continuous recording segment. A validity mask excludes future targets beyond the segment boundary.

\subsection{Teacher-Guided Residual RL}
\label{sec:suppl_residual_details}

\paragraph{Teacher labels.}
Each task uses an independently trained residual policy guided by a task-specific rule-based teacher. The teacher leverages geometric and contact information during simulation to generate a normalized six-dimensional local pose correction $a_t^T\in[-1,1]^6$ and a binary intervention label $g_t^T\in\{0,1\}$. The teacher intervenes when local action refinement is required and assigns zero correction when the nominal VLA action can proceed. The student actor receives robot states, estimated geometry and uncertainty, frozen force latents, nominal actions, and correction history, while the critic additionally accesses nine privileged simulator features during training.

\paragraph{USB teacher.}
The teacher activates after three consecutive valid observations with a lateral error below 8~mm, planar uncertainty below 2~mm, and a tip height between $-30$ and $20$~mm relative to the socket opening. It then uses simulator geometry to center the plug and correct its orientation. The lateral and rotational gains are 0.35 and 0.25, with per-axis corrections capped at 0.2~mm and 0.8~mrad. It descends by 0.15~mm per step when the lateral and angular errors are below 0.3~mm and 0.03~rad, or once the tip is more than 0.8~mm inside the socket. Force above 10~N triggers a 0.15~mm lift. Above 12~N, the teacher scales lateral corrections by 0.2. Five consecutive reliable estimates with depth above 11.8~mm and lateral error below 0.8~mm trigger a hold at $g_t^T=1$ with zero pose increments. The teacher resumes correction when a reliable estimate gives a depth below 9.8~mm or lateral error above 1.2~mm.

\paragraph{Actor observations.}
The residual actor receives a 128-dimensional observation comprising joint positions and velocities (14D), estimated geometric errors and uncertainty (8D), force latent features (32D), nominal and executed joint-target differences (14D), relative pose differences (12D), future nominal joint-target differences (35D), previous corrections and policy outputs (12D), and the measured gripper width (1D). Each future target is expressed as an offset from the current nominal joint target. These offsets give the actor a five-step view of the planned arm motion when it chooses the next local pose correction.

\newpage
\paragraph{Policy networks.}
The critic appends nine privileged simulator features to the actor observation for a total of 137 inputs. The actor uses three 256-unit Tanh hidden layers with LayerNorm after the first, and the critic uses two 256-unit Tanh hidden layers. The actor predicts six bounded pose corrections and a sigmoid-activated continuous gating weight. The critic predicts the scalar state value.

\paragraph{Distillation.}
The actor emits six correction outputs $\mu_{b,1:6}$ and a gate logit $\mu_{b,7}$ for sample $b$. The action loss uses samples with $g_b^T=1$, and the gate loss uses the entire batch.
\begin{equation}
\begin{aligned}
\mathcal L_{\mathrm{act}}&=\frac{\sum_b g_b^T\sum_{i=1}^{6}(\tanh\mu_{b,i}-a^T_{b,i})^2}{6\max(\sum_b g_b^T,1)},\\
\mathcal L_{\mathrm{gate}}&=\operatorname{BCEWithLogits}(\mu_{b,7},g_b^T),\\
\mathcal L_{\mathrm{imit}}&=\mathcal L_{\mathrm{act}}+0.15\mathcal L_{\mathrm{gate}}.
\end{aligned}
\label{eq:suppl_teacher_loss}
\end{equation}
The teacher executes actions for the initial quarter of collection. The probability of student execution then increases linearly to $0.6$. After each collection cycle, we sample batches of up to 2,048 from a replay buffer of 65,536 teacher-labeled observations and perform 24 supervised updates with Adam at $3\times10^{-4}$. For USB insertion, distillation uses approximately 600,000 environment transitions.

\paragraph{PPO.}
PPO starts from the distilled actor and decays the imitation weight over $n$ environment transitions. The actor supplies the rollout actions, and the teacher labels the same observations for the imitation term.
\begin{equation}
\begin{aligned}
\mathcal L_{\mathrm{RL}}&=\mathcal L_{\mathrm{PPO}}+\lambda_T(n)\mathcal L_{\mathrm{imit}},\\
\lambda_T(n)&=0.15\left(1-\min\!\left(1,\frac{n}{10^6}\right)\right)+0.02.
\end{aligned}
\label{eq:suppl_teacher_decay}
\end{equation}
The imitation weight decreases from $0.17$ to $0.02$ over one million PPO transitions. The nominal VLA, force encoders, and geometric estimators remain frozen during this stage. The 10-Hz policy takes one control step per 12 physics steps at 120~Hz. The standard PPO configuration uses 128 parallel environments, a 64-step rollout, discount $\gamma=0.995$, GAE $\lambda=0.95$, learning rate $10^{-4}$, a clip threshold of $0.12$, four epochs, minibatches of 2,048, entropy weight $5\times10^{-4}$, and a Smooth L1 value loss weighted by $0.5$. We clip gradient norm at 1 and stop updates at approximate KL $0.025$. For the USB teacher ablation in Figure~\ref{fig:teacher_ablation_ppo}, both runs use a learning rate of $3\times10^{-5}$, a clip threshold of $0.08$, and one million environment transitions.

\vspace{2.7pt}
At each validation checkpoint, the deterministic actor runs on 12 held-out cases that alternate between zero and 3~mm planar fixture offsets. The shifted cases span different directions in the fixture plane. We rank checkpoints by the number of successful trials, using the number of trials that reach insertion as the tiebreaker.

\newpage
\noindent
\begin{minipage}{\columnwidth}
    \centering
    \captionsetup{type=table}
    \caption{USB insertion reward terms before scaling for PPO.}
    \label{tab:suppl_usb_reward}
    \renewcommand{\arraystretch}{1.08}
    \begin{tabularx}{\columnwidth}{@{}l@{\hspace{0.75em}}>{\raggedright\arraybackslash}X@{}}
        \toprule
        Term & Contribution \\
        \midrule
        Task progress & $\Phi(s_{t+1})-\Phi(s_t)$ \\
        Terminal outcome & $+100$ on success, $-50$ on failure \\
        Contact force & $-0.02 H_1([F_t-5]_+/5)$ \\
        Correction magnitude & $-0.004\langle b_t^2\rangle$ \\
        Correction smoothness & $-0.002\langle (b_t-b_{t-1})^2\rangle$ \\
        Policy smoothness & $-0.01\langle(a_t-a_{t-1})^2\rangle$ \\
        Time and gating & $-0.004-0.0002\alpha_t$ \\
        \bottomrule
    \end{tabularx}
\end{minipage}
\par

\paragraph{Reward.}
PPO scales the sum of the USB reward terms in Table~\ref{tab:suppl_usb_reward} by $0.05$. In the progress potential $\Phi$, distance to the port contributes a clipped linear term with weight 2 and a scale of 200~mm. The exponential terms for lateral error, positive geometric interference, and grasp slip use weights 4, 2, and 2 and scales of 1.5, 0.4, and 3~mm, respectively. The insertion depth term has weight 8 and clips the fraction of the required depth to $[0,1]$. This potential uses tool and fixture poses from the simulator.

The force term uses the peak norm $F_t$ of the tared wrist force across the 12 physics substeps, in newtons. Here $[\cdot]_+$ is the positive part and $H_1$ is the Huber function with unit threshold. The contact penalty starts above 5~N and grows quadratically up to 10~N, above which it grows linearly. The applied pose offset $b_t$ is divided by its per-axis bounds, and $a_t$ contains the six normalized policy corrections and the gate. Each angle bracket denotes the mean across the corresponding vector components. The correction costs use the accepted pose offsets. The policy smoothness term also penalizes changes in the requested local increments and gate before the controller applies its execution constraints.

\subsection{Geometry Estimation and Execution}
\label{sec:suppl_geometry_details}

\paragraph{Observation space.}
The four primary tasks share an eight-dimensional observation comprising relative position $\hat e_t^p\in\mathbb R^3$, rotation vector $\hat e_t^R\in\mathbb R^3$, and uncertainties $(u_{xy},u_R)$. Single-peg insertion uses axis tilt with fixed yaw. Frozen estimators process front-view and wrist-view RGB, with training labels derived from forward kinematics and simulated part and fixture poses.

\paragraph{Task-specific observers.}
USB insertion and plate sliding use GeoNets with three $128\times96$ views (front TCP crop, resized wrist image, and wrist-object crop) and 43 robot and calibration features. The CNN branches use channels $(24,32,48,64,64)$, SiLU activations, and $3\times4$ pooling, followed by a $256\!\to\!128\!\to\!6$ regression head. Dual-peg insertion uses a two-view PoseNet with $64\times64$ RGB crops, color masks, and a $192\!\to\!96\!\to\!6$ head. The single-peg observer predicts nine means and log-variances, while a front-view heatmap network localizes the fixture opening.

\newpage
\paragraph{Training and noise.}
GeoNet and PoseNet use Smooth L1 loss ($\beta=0.3$). The factorized observer uses Gaussian NLL with a $0.2$-weighted Smooth L1 term, while fixture localization uses spatial cross-entropy. All estimators remain frozen during PPO. Simulated geometry is then perturbed using empirical RGB estimation errors:

\begin{equation}
\begin{aligned}
\hat e_t^p &= e_t^p + R_{\mathrm{TCP}}(\epsilon_b^p+\epsilon_n^p),\\
\hat e_t^R &= e_t^R + \epsilon_b^R+\epsilon_n^R.
\end{aligned}
\label{eq:suppl_geom_noise}
\end{equation}
The episode bias $\epsilon_b$ remains fixed, while $\epsilon_n$ updates at the visual cadence. Bias/noise scales are $0.8/0.3$ (single-peg), $0.4/0.35$ (dual-peg), $0.8/0.5$ (USB), and $0.4/0.35$ (plate sliding). Dual-peg additionally uses simulated RGB refinement with the frozen observer.

USB and plate-sliding GeoNets use two-model ensembles trained for 20 epochs with AdamW (learning rate $3\times10^{-4}$, weight decay $10^{-4}$; batch size 256). Near-contact frames (vertical offset below 2~cm) are sampled three times more frequently, with RGB intensity augmentation in $[0.85,1.15]$. Checkpoints are selected using held-out 90th-percentile planar error on near-contact frames.

\paragraph{Action refinement.}
Given nominal pose $(\bar p_t,\bar R_t)$ and previous accepted pose $(p_{t-1}^{\mathrm{acc}},R_{t-1}^{\mathrm{acc}})$, the scaled correction $(\delta p_t,\delta\omega_t)$ forms a candidate pose blended by $\alpha_t=\sigma(\mu_{t,7})$:
\begin{equation}
\begin{aligned}
p_t^{\mathrm{cand}} &= p_{t-1}^{\mathrm{acc}}+\delta p_t,\\
R_t^{\mathrm{cand}} &= \operatorname{Exp}(\delta\omega_t)R_{t-1}^{\mathrm{acc}},\\
p_t^\star &= (1-\alpha_t)\bar p_t+\alpha_t p_t^{\mathrm{cand}},\\
R_t^\star &= \operatorname{Exp}\!\left(\alpha_t\operatorname{Log}(R_t^{\mathrm{cand}}\bar R_t^\top)\right)\bar R_t.
\end{aligned}
\label{eq:suppl_candidate_pose}
\end{equation}
All seven tasks use this formulation. Tanh-bounded corrections are scaled by task-specific steps, typically $(0.6,0.6,0.35)$~mm in translation and $0.002$~rad per rotation axis. L-slot uses 1~mm planar steps. The gate interpolates between the nominal target ($\alpha_t=0$) and candidate ($\alpha_t=1$) on $\mathbb R^3\times SO(3)$. Infeasible residual IK falls back to the nominal target, and final commands satisfy workspace, joint, velocity, acceleration, and tracking-gap constraints. During PPO, the actor receives geometry perturbed with empirical RGB observer errors. Simulator poses supply geometry labels and teacher targets, and the critic uses privileged simulator features during training. On the robot, the frozen observer estimates the same geometry quantities from front and wrist images for the deployed actor.

For USB insertion, the tracking check compares the blended target with the measured end-effector position. It allows a gap of 2~mm along each planar axis, 15~mm downward, and 5~mm upward. When the nominal gap exceeds a limit, the check permits that nominal displacement as the largest gap in the corresponding direction. It applies this rule independently along the three translation axes.

\newpage
\smallskip\noindent
\begin{minipage}{\columnwidth}
    \centering
    \captionsetup{type=table}
    \caption{USB-insertion success over 50 held-out simulation cases and 50 real-robot trials per variant.}
    \label{tab:usb_encoder_ablation}
    \small
    \setlength{\tabcolsep}{3pt}
    \renewcommand{\arraystretch}{1.14}
    \renewcommand{\tabularxcolumn}[1]{m{#1}}
    \begin{tabularx}{\columnwidth}{@{}>{\raggedright\arraybackslash}Xcccc@{}}
        \toprule
        \multirow{2}{*}{Variant} & \multirow{2}{*}{Sim.} & \multicolumn{3}{c}{Real robot} \\
        \cmidrule(l){3-5}
        & & In-domain & OOD & Overall \\
        \midrule
        \rowcolor{cvprblue!12}
        \textbf{FH-VLA (full)} & \textbf{82\%} & \shortstack{36/45\\(80.0\%)} & \shortstack{2/5\\(40.0\%)} & \shortstack{\textbf{38/50}\\\textbf{(76.0\%)}} \\
        w/o trend alignment & 26\%
            & \shortstack{35/45\\(77.8\%)}
            & \shortstack{0/5\\(0.0\%)}
            & \shortstack{35/50\\(70.0\%)} \\
        w/o shared prediction & 28\%
            & \shortstack{21/45\\(46.7\%)}
            & \shortstack{0/5\\(0.0\%)}
            & \shortstack{21/50\\(42.0\%)} \\
        Single-timescale & 12\%
            & \shortstack{25/45\\(55.6\%)}
            & \shortstack{0/5\\(0.0\%)}
            & \shortstack{25/50\\(50.0\%)} \\
        \bottomrule
    \end{tabularx}
\end{minipage}
\par\smallskip

\section{Ablation and Contact Analysis}
\label{sec:suppl_additional_analysis}

\subsection{Encoder Ablation and USB Contact}
\label{sec:usb_encoder_ablation}

We co-train a separate VLA for each frozen encoder variant and evaluate their performance on USB insertion (Table~\ref{tab:usb_encoder_ablation}). All variants share the same 50 held-out simulation cases, evaluated separately from the 25-case contact analysis. The full encoder achieves 82\% success, compared with 26\% without trend alignment, 28\% without shared future prediction, and 12\% with a single-timescale architecture.

Each encoder variant is further evaluated on 45 in-domain and five out-of-domain real-robot trials. Overall, the full encoder successfully completes 38 of 50 trials (76\%). Removing trend alignment slightly reduces in-domain successes from 36 to 35. The full encoder also succeeds in two of the five out-of-domain trials, while all three ablated variants record zero out-of-domain successes.

\paragraph{Paired USB contact trials.}
FH-VLA and FARVLA share a nominal policy and 25 simulated initial conditions. Of the trials with different outcomes, FARVLA alone succeeds in 11 and FH-VLA alone in one. Two FARVLA trials stay below the 0.15~N contact threshold. In the 23 pairs where both methods cross that threshold, mean peak force decreases from $3.51\pm0.94$~N to $2.17\pm1.07$~N, a reduction of about 38\%. Across all 25 matched cases, FARVLA reduces median terminal XY error from 3.52 to 0.48~mm and median Z error from 12.23 to 0.10~mm.

Across the encoder ablations, real-robot effects vary by component. Removing shared prediction reduces in-domain success from 80.0\% to 46.7\%. The single-timescale encoder reaches 55.6\%, and the variant without trend alignment reaches 77.8\%. The OOD set comprises five trials per variant, and the full encoder completes two of them. Peak force measures contact intensity on the 23 pairs that cross the force threshold. Terminal position error measures final alignment across the full set of 25 matched cases. The paired setup holds the nominal policy and initial configurations fixed to compare contact loading during the motion and the final alignment of the tool at the end of each rollout.

\newpage
\smallskip\noindent
\begin{minipage}{\columnwidth}
    \centering
    \captionsetup{type=figure}
    \includegraphics[width=\columnwidth]{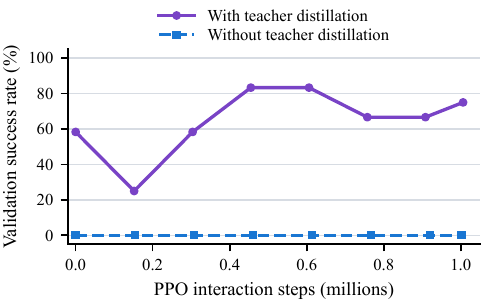}
    \caption{USB validation success during PPO (12 cases).}
    \label{fig:teacher_ablation_ppo}
\end{minipage}
\par

\smallskip\noindent
\begin{minipage}{\columnwidth}
    \centering
    \captionsetup{type=table}
    \caption{USB insertion on 25 simulated trials per method.}
    \label{tab:teacher_ablation}
    \small
    \setlength{\tabcolsep}{5pt}
    \renewcommand{\arraystretch}{1.08}
    \begin{tabularx}{\columnwidth}{Xc}
        \toprule
        Method & Success (S/N, \%) $\uparrow$ \\
        \midrule
        \rowcolor{cvprblue!12}
        \textbf{FARVLA} & \textbf{17/25 (68\%)} \\
        FARVLA w/o teacher distillation & 8/25 (32\%) \\
        FH-VLA & 7/25 (28\%) \\
        \bottomrule
    \end{tabularx}
\end{minipage}
\par\smallskip

\subsection{Teacher and Gate Ablations}
\label{sec:teacher_ablation}

Figure~\ref{fig:teacher_ablation_ppo} counts environment interactions collected during PPO. Teacher distillation initializes one policy before PPO. This policy succeeds in ten of twelve validation cases (83.3\%) at roughly 0.45 million PPO transitions. The run without distillation records zero successes across all \mbox{measured validation checkpoints}.

Table~\ref{tab:teacher_ablation} reports a separate simulation evaluation with 25 trials per method. FARVLA succeeds in 17 trials, compared with eight for the policy trained without teacher distillation and seven for FH-VLA. Distillation increases held-out success by 36 percentage points in this comparison.

\paragraph{Fixed-weight controls.}
The main-paper fixed-weight ablation uses 50 trials per task in each domain. The $\alpha=0$ condition executes the FH-VLA action. At $\alpha=0.5$ and $\alpha=1$, the same trained residual actor produces the motion correction, and the fixed weight replaces its learned gate during inference. These variants measure how the trained controller responds to a constant mixing weight.

\vspace{1.2pt}
The validation curve reports the success fraction at each PPO checkpoint. Each of the 12 validation cases contributes 8.3 percentage points. In the separate 25-trial evaluation, teacher-distilled FARVLA succeeds in 68\% of trials, versus 32\% without distillation and 28\% for FH-VLA. The main fixed-weight evaluation yields 70.0\%/63.5\% simulation/real success at $\alpha=0.5$ and 18.0\%/31.0\% at $\alpha=1$, compared with 86.0\%/72.0\% for learned gating. Relative to FH-VLA, fixing the weight at 0.5 increases the four-task mean success by 5.0 percentage points in simulation and reduces it by 4.0 points on the physical robot.

\begin{figure*}[t]
    \begin{minipage}{\textwidth}
        \centering
        \captionsetup{type=figure}
        {\small
        \setlength{\tabcolsep}{0pt}
        \begin{tabularx}{\textwidth}{@{}*{7}{>{\centering\arraybackslash}X}@{}}
            Single-peg & Dual-peg & USB & Plate slide & L-slot & Shaped peg & Sleeve
        \end{tabularx}}
        \vspace{1mm}

        \includegraphics[width=\textwidth]{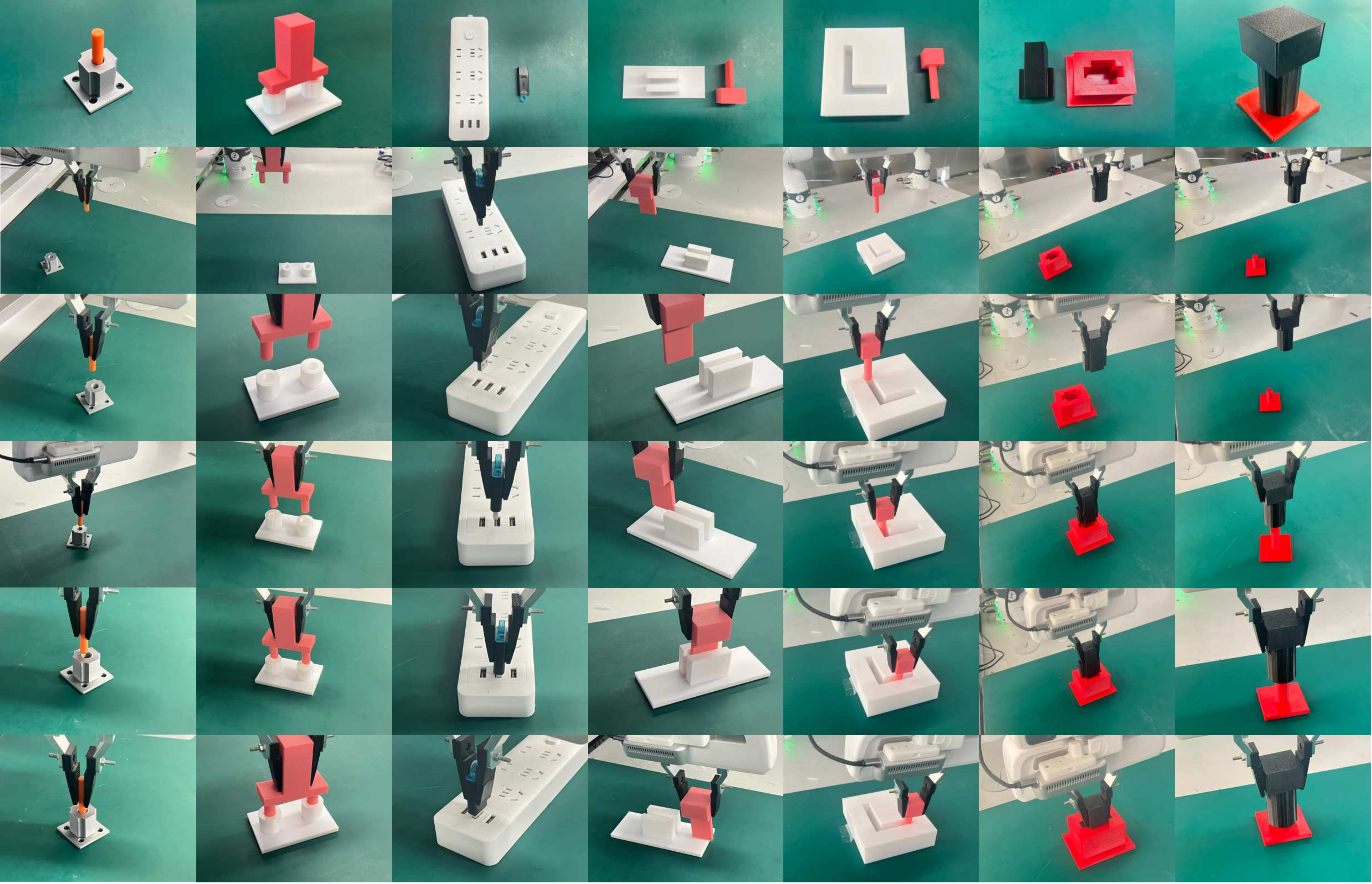}
        \caption{Task objects, fixtures, and successive execution stages for the seven real-robot tasks. Each column shows a different task.}
        \label{fig:seven_task_sequences}
    \end{minipage}
\end{figure*}

\section{Additional Contact-Rich Tasks}
\label{sec:additional_contact_tasks}
\subsection{Training and Evaluation Protocol}
Figure~\ref{fig:seven_task_sequences} shows the seven sets of objects, fixtures, and representative execution stages. Each additional task follows the same training protocol in Sec.~\ref{sec:suppl_demonstrations} with a separate teacher and residual policy for each task. These additional tasks introduce different contact geometries and motion constraints while retaining the same overall learning framework.

The robot starts each simulated evaluation trial with the part already grasped. Trials run for up to 60~s at 120~Hz physics and 10~Hz policy control. The 50 cases per task include ten nominal cases, twenty with 2--5\,mm planar fixture offsets, and twenty with 10--20\,mm offsets. All compared methods share identical initial cases and random seeds. These perturbations evaluate policy robustness to different degrees of spatial displacement from the nominal fixture position under varying geometric alignment conditions. On the robot, each method runs 50 trials per task.

\paragraph{Baselines.}
The $\pi_0$ and $\pi_{0.5}$ baselines use images, robot state, and language. ForceVLA and TA-VLA variants receive six-axis wrenches or learned force latents. ForceVLA or TA-VLA cases interrupted by infeasible joint targets are rerun with bounded chunk transitions from identical initial conditions. Both $\pi$ baselines use bounded interpolation. Each case counts once per method.

\subsection{Simulation Success Criteria}
\paragraph{L-slot sliding.}
The robot inserts the grasped pin into an L-shaped groove and follows two segments of 60 and 50~mm with continuous corrections. Success requires staying within lateral and height limits, passing the checkpoints in order, and reaching within 4~mm of the final waypoint. Ordered checkpoints require traversal of both groove segments before reaching the target.

\paragraph{Shaped-peg insertion.}
The robot aligns the cross-shaped peg and reaches its prescribed seating depth while maintaining the correct orientation during the insertion. The final configuration requires a planar error below 1.2~mm, a height error below 2~mm, geometric interference below 0.2~mm, and insertion-axis tilt below $3^\circ$.

\paragraph{Sleeve-on-post assembly.}
The robot seats a sleeve of inner radius 8.8~mm on a post of radius 8~mm and height 44~mm, using the shaped-peg tolerances. The radii give a nominal radial clearance of 0.8~mm. The gripper maintains its grasp through insertion and settling. For success, the sleeve must remain seated at the target pose for a continuous interval of 0.5~s. The maximum changes in position and orientation must remain below 0.2~mm and $1^\circ$, respectively, throughout the holding interval.

\begin{table*}[t]
\begin{minipage}{\textwidth}
    \centering
    \captionsetup{type=table}
    \caption{Success rates (\%) over 50 trials per task and domain. $\Delta$ is the gain over the underlined baseline.}
    \label{tab:additional_task_results}
    \small
    \setlength{\tabcolsep}{3pt}
    \begin{tabularx}{\textwidth}{l*{8}{>{\centering\arraybackslash}X}}
        \toprule
        \multirow{2}{*}{Method} & \multicolumn{4}{c}{Simulation} & \multicolumn{4}{c}{Real robot} \\
        \cmidrule(lr){2-5}\cmidrule(lr){6-9}
            & L-slot & \shortstack{Shaped\\peg} & \shortstack{Sleeve\\on post} & Average & L-slot & \shortstack{Shaped\\peg} & \shortstack{Sleeve\\on post} & Average \\
        \midrule
        \multicolumn{9}{@{}l}{\textit{Baselines}} \\
        $\pi_0$ & 64 & 32 & 50 & 48.7 & 22 & 34 & 28 & 28.0 \\
        $\pi_{0.5}$ & 52 & 44 & 46 & 47.3 & 12 & 40 & 44 & 32.0 \\
        ForceVLA & 58 & 34 & \underline{64} & 52.0 & 46 & 44 & 40 & 43.3 \\
        TA-VLA & \underline{78} & \underline{48} & 62 & \underline{62.7} & \underline{66} & \underline{60} & \underline{50} & \underline{58.7} \\
        \midrule
        \multicolumn{9}{@{}l}{\textit{Proposed method}} \\
        \rowcolor{cvprblue!12}
        \textbf{FARVLA (full)} & \textbf{92} & \textbf{78} & \textbf{76} & \textbf{82.0} & \textbf{72} & \textbf{66} & \textbf{68} & \textbf{68.7} \\
        \midrule
        \rowcolor{cvprblue!6}
        \textit{$\Delta$ vs. best baseline (pp)} & +14 & +30 & +12 & +19.3 & +6 & +6 & +18 & +10.0 \\
        \bottomrule
    \end{tabularx}
\end{minipage}
\end{table*}

\newpage
\subsection{Performance on the Additional Tasks}
Table~\ref{tab:additional_task_results} reports the results on the three additional tasks. FARVLA averages 82.0\% in simulation and 68.7\% on the robot. Compared with TA-VLA, these rates give a gain of 19.3 points in simulation and 10.0 points on the robot. Across the 150 trials in each domain, these gains correspond to 29 additional successes in simulation and 15 on the robot. These improvements extend the effectiveness of FARVLA to additional contact-rich manipulation scenarios.
Relative to the strongest task baseline, the simulation gains are 14 points on L-slot sliding, 30 on shaped-peg insertion, and 12 on sleeve-on-post assembly. On the robot, the corresponding gains are 6, 6, and 18 points. The largest gain thus occurs on shaped-peg insertion in simulation and sleeve-on-post assembly on the robot. Notably, FARVLA outperforms the strongest baseline on every additional task. The improvements cover both constrained sliding motions and insertion tasks with distinct alignment requirements. These results demonstrate consistent improvements across the different contact geometries and task-specific manipulation requirements tested in both domains.

\newpage
\paragraph{Performance across domains.}
The gap between simulation and real-robot success for FARVLA is 20 percentage points on L-slot sliding, 12 on shaped-peg insertion, and eight on sleeve-on-post assembly. FARVLA's per-task success spans 76--92\% in simulation and 66--72\% across the corresponding robot trials. These results highlight the transferability of the learned policies across simulation and real-world contact-rich manipulation tasks.

\paragraph{Seven-task evaluation.}
Across the four primary tasks and the three additional tasks, FARVLA succeeds in 295/350 simulation trials (84.3\%) and 247/350 real-robot trials (70.6\%). TA-VLA succeeds in 221/350 (63.1\%) and 220/350 (62.9\%). The corresponding aggregate gains are 21.1 percentage points in simulation and 7.7 on the robot. Each task contributes 50 trials per domain to these totals. Of the 74 additional simulation successes over TA-VLA, 45 come from the primary tasks and 29 from the additional tasks. The 27 extra successes on hardware are distributed more evenly across the task sets, with 12 from the four primary tasks and 15 from the three additional contact tasks.

\newpage
\smallskip\noindent
\begin{minipage}{\columnwidth}
    \centering
    \captionsetup{type=table}
    \caption{Mean success (\%) across the three additional tasks.}
    \label{tab:additional_task_component_ablations}
    \small
    \setlength{\tabcolsep}{5pt}
    \renewcommand{\arraystretch}{1.08}
    \begin{tabularx}{\columnwidth}{Xcc}
        \toprule
        Configuration & \multicolumn{2}{c}{Mean success rate (\%)} \\
        \cmidrule(lr){2-3}
         & Sim. $\uparrow$ & Real $\uparrow$ \\
        \midrule
        \multicolumn{3}{@{}l}{\textit{TA-VLA architecture}} \\
        Baseline & 62.7 & 58.7 \\
        + Force encoder (FH-VLA) & 65.3 & 58.0 \\
        + Residual RL & 76.7 & 65.3\\
        \rowcolor{cvprblue!12}
        \textbf{+ Encoder + RL (FARVLA)} & 82.0 & 68.7  \\
        \midrule
        \multicolumn{3}{@{}l}{\textit{ForceVLA architecture}} \\
        Baseline & 52.0 & 43.3 \\
        + Force encoder & 56.7 & 58.7 \\
        + Residual RL & 76.7 & 61.3\\
        + Force encoder + residual RL & 78.0 & 66.7 \\
        \bottomrule
    \end{tabularx}
\end{minipage}
\par\smallskip

\subsection{Force Encoding and Residual RL}
Table~\ref{tab:additional_task_component_ablations} compares force encoding and residual RL for TA-VLA and ForceVLA across three additional tasks. Each backbone has four configurations with and without the two components; rates average 50 trials per task in each domain.

Comparing the baseline with the encoder-only variant assesses learned force encoding without RL, while comparing the RL-only and combined variants shows its effect alongside residual refinement. The baseline-to-RL and encoder-to-combined comparisons likewise examine residual refinement under both representations.

In the encoder-equipped configurations, the domain-specific encoder supplies the learned force representation to the nominal VLA. Residual RL refines actions from the frozen nominal policy using force feedback and geometric observations. The ablation therefore evaluates policy conditioning and action refinement both separately and together within each backbone. All four configurations use the same task definitions and evaluation counts within each domain.

\newpage
Adding residual RL to the original TA-VLA increases mean success from 62.7\% to 76.7\% in simulation and from 58.7\% to 65.3\% on the robot. The corresponding ForceVLA rates increase from 52.0\% to 76.7\% and from 43.3\% to 61.3\%. When the encoder is already present, adding RL increases TA-VLA's rates from 65.3\% to 82.0\% in simulation and from 58.0\% to 68.7\% on the robot. For ForceVLA, the corresponding changes are from 56.7\% to 78.0\% and from 58.7\% to 66.7\%.

The effect of force encoding also varies with the backbone and the presence of RL. Without RL, the real-robot mean changes from 58.7\% to 58.0\% for TA-VLA and from 43.3\% to 58.7\% for ForceVLA. With RL, adding the encoder raises real-robot success from 65.3\% to 68.7\% and from 61.3\% to 66.7\%, respectively. Across the 150 real-robot trials per configuration, these latter gains correspond to five additional successes for TA-VLA and eight for ForceVLA.

In simulation, the encoder alone raises TA-VLA from 62.7\% to 65.3\% and ForceVLA from 52.0\% to 56.7\%. Both RL-only variants achieve 115 successes across their 150 trials. Adding the encoder increases these totals to 123 for TA-VLA and 117 for ForceVLA, giving gains of eight and two successes, respectively. The simulation and robot comparisons therefore show different marginal gains for the same pair of components.

Combining both components gives the highest mean success within each backbone in both domains. The gap between the two backbones is also smaller for the combined configurations: TA-VLA exceeds ForceVLA by 4.0 percentage points in simulation and 2.0 points on the robot, compared with approximately 10.7 and 15.3 points between their original baselines, computed from trial counts. For the combined configurations, these gaps correspond to six additional successful trials in simulation and three on the robot, with each method evaluated over 150 trials across the same three tasks in each domain.

\end{document}